%% file: iclr2027_conference.tex
\documentclass{article} 
\usepackage{iclr2027_conference,times}

\input{math_commands.tex}

\usepackage{hyperref}
\usepackage{url}

\usepackage{graphicx}
\usepackage{booktabs}
\usepackage{multirow}

\usepackage{amssymb}
\usepackage{wrapfig}
\usepackage{caption}

\usepackage{algorithm}
\usepackage{algpseudocode}

\title{VEC-TTA: Visual-Evidence-Calibrated Test-Time Adaptation for Compact Multimodal Language Models}

\author{
\begin{minipage}[t]{0.31\textwidth}
    \centering\normalfont
    \textbf{Chen He} \\
    University of Electronic Science 
    and Technology of China 
\end{minipage}
\begin{minipage}[t]{0.31\textwidth}
    \centering\normalfont
    \textbf{Ping Hu} \\
    University of Electronic Science 
    and Technology of China 
\end{minipage}
\begin{minipage}[t]{0.31\textwidth}
    \centering\normalfont
    \textbf{Lei Wang} \\
    Singapore Management 
    University 
\end{minipage}
\\
\\
\begin{minipage}[t]{0.31\textwidth}
    \centering\normalfont
    \textbf{Yuhao Wu} \\
    Singapore University of 
    Technology and Design 
\end{minipage}
\begin{minipage}[t]{0.31\textwidth}
    \centering\normalfont
    \textbf{Fumin Shen}\thanks{Corresponding author.} \\
    University of Electronic Science 
    and Technology of China 
\end{minipage}
\begin{minipage}[t]{0.31\textwidth}
    \centering\normalfont
    \textbf{Heng Tao Shen} \\
    Tongji University 
\end{minipage}
}

\iclrfinalcopy 
\begin{document}

\maketitle
\lhead{}

\begin{abstract}
Test-time computation provides an opportunity to improve multimodal large language models (MLLMs) beyond their pretrained capabilities.
However, reinforcing model predictions does not ensure that the resulting answers are driven by query-relevant visual evidence.
Models can favor answers elicited without visual evidence even when the original image is present, and retain original answers after critical visual evidence is altered.
To address these limitations, we propose \textbf{Visual Evidence Calibrated Test-Time Adaptation (VEC-TTA)}, an instance-specific adaptation framework for compact MLLMs that performs temporary low-rank updates while keeping the backbone frozen.
Specifically, VEC-TTA comprises three complementary modules:
(1) Query-Conditioned Evidence Elicitation (QEE), which constructs pseudo-supervision from the current image--query instance;
(2) Invariant Evidence Consolidation (IEC), which supplements answer fitting with visual consistency, jointly fitting pseudo-targets and aligning predictions across online content-preserving views; and
(3) Counterfactual Evidence Calibration (CEC),which constrains persistent answer support by encouraging stronger support for the same pseudo-target when visual content is present than when it is removed.
Experiments on two compact MLLMs across multiple benchmarks show consistent improvements over representative test-time methods.
\end{abstract}

\section{Introduction}

\begin{figure}[!htb]
	\centering
    \includegraphics[width=0.95\textwidth]{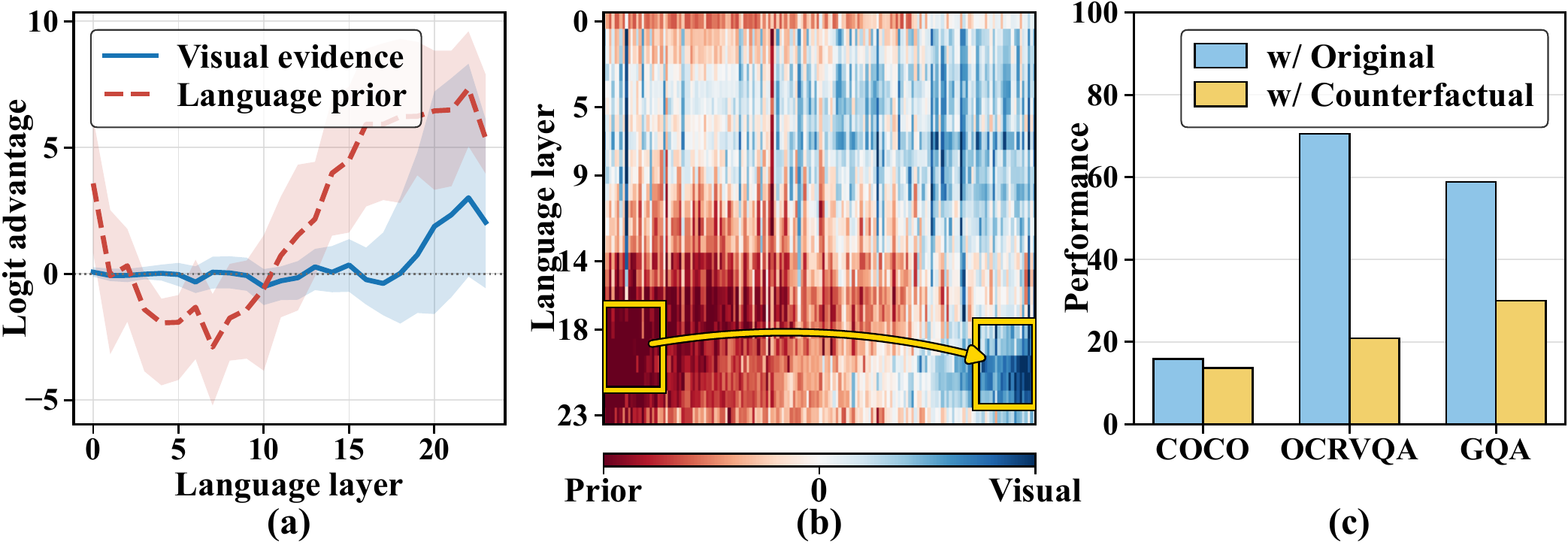}
    \vspace{-2mm}
    \caption{
    Diagnostics motivating VEC-TTA: 
    (a) Layer-wise visual-evidence and language-prior diagnostics.
    (b) Per-instance logit margins across language layers.
    (c) Qwen3-VL-2B performance under original and annotated counterfactual images.
    }
	\label{fig:intro}
   \vspace{-2mm}
\end{figure}

Multimodal large language models (MLLMs) \cite{marafioti2025smolvlm,yang2025qwen3,lu2025ovis2} support a range of image-conditioned tasks, including visual question answering and image captioning.
Beyond their pretrained capabilities, additional computation at test time provides an opportunity to improve their predictions.
Test-time scaling (TTS) \cite{wang2025test,hu2026pacore} allocates this computation to exploring and aggregating predictions from a frozen model, whereas test-time adaptation (TTA) \cite{lafon2026cliptta,dastmalchi2025etta,kaya2026efficient} temporarily updates model parameters using inference-time signals to enable instance-specific correction.
However, accuracy improvements alone do not characterize whether the prediction is grounded in the given image \cite{sun2025mitigating}.
A generative MLLM may produce the correct answer without relying sufficiently on the relevant visual content \cite{liu2025role,shi2026mme}.

In this work, we focus on compact MLLMs and examine how visual evidence and language priors contribute to their predictions, using the diagnostics in Figure~\ref{fig:intro}.
Specifically, Figure~\ref{fig:intro}(a) shows that visual evidence gains influence in later layers, but the language-prior advantage grows more rapidly and remains stronger near the output.
This pattern suggests that the presence of visual information does not necessarily translate into a preference for the reference answer near the output.
Figure~\ref{fig:intro}(b) further reveals substantial variation across samples. 
For some instances, the answer elicited under the null-visual condition remains favored in later layers even when the original image is present, whereas others establish a clear preference for the reference answer. 
These cases suggest that the presence of visual input alone may be insufficient to overcome answer preferences that persist without visual evidence. 
At the behavioral level, Figure~\ref{fig:intro}(c) shows that the model retains substantial performance against the original references even after counterfactual images alter critical visual evidence. 
This persistence suggests that predictions can remain anchored to answers that are no longer supported by the modified evidence.

Together, these observations reveal two related limitations in how model predictions reflect visual evidence:
(1) even with the original image present, the model can favor an answer elicited without visual evidence over the reference answer; and
(2) when critical visual evidence is altered, predictions can remain anchored to the original answer despite the change in its visual support.

\begin{figure*}[!htb]
	\centering
    \includegraphics[width=0.98\textwidth]{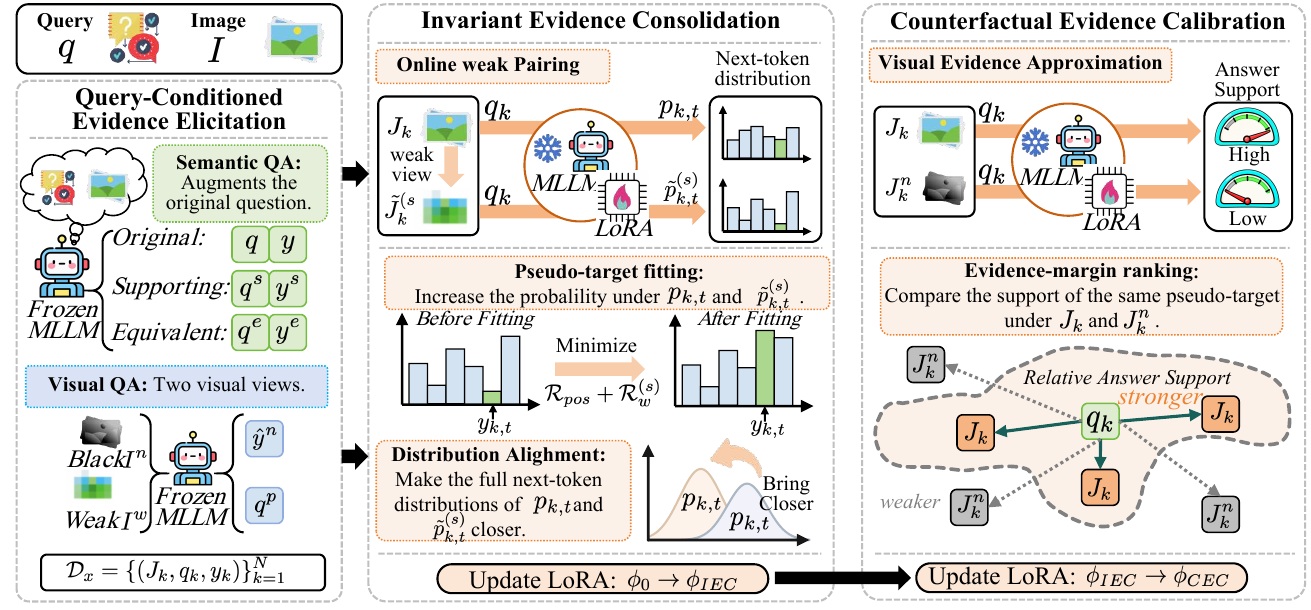}
    \vspace{-3mm}
    \caption{
    Overview of the VEC-TTA: 
    (1) QEE constructs query-conditioned pseudo-supervision.
    (2) IEC combines pseudo-target fitting with cross-view consistency.
    (3) CEC further calibrates relative support for each pseudo-target between its associated image and an all-black counterpart.
    }
	\label{fig:fram}
    \vspace{-5mm}
\end{figure*}

Motivated by these observations, we propose a novel framework termed \textbf{Visual Evidence Calibrated Test-Time Adaptation (VEC-TTA)}.
VEC-TTA adapts a compact MLLM to each image--query pair through temporary low-rank updates while keeping the backbone parameters frozen.
As illustrated in Figure~\ref{fig:fram}, VEC-TTA comprises three complementary modules:
(1) \textit{Query-Conditioned Evidence Elicitation (QEE)}, which constructs query-conditioned pseudo-supervision from auxiliary questions and visual variations;
(2) \textit{Invariant Evidence Consolidation (IEC)}, which supplements answer agreement with visual consistency, jointly fitting pseudo-targets and aligning predictions across content-preserving views;
(3) \textit{Counterfactual Evidence Calibration (CEC)}, which constrains persistent answer support when visual content is absent. 
It encourages stronger support for the same pseudo-target under its associated image than under an all-black counterpart.
Specifically, IEC and CEC extend pseudo-answer fitting with constraints on prediction consistency when visual content is preserved and relative answer support when it is removed.

Our contributions are summarized as follows:
\begin{itemize}
    \item We propose VEC-TTA, an instance-specific adaptation framework that complements query-conditioned pseudo-answer fitting with explicit constraints across visual conditions.
    \item We develop IEC for joint pseudo-target fitting and cross-view consistency, and CEC for relative-support calibration between associated images and all-black counterparts.
    \item Experiments on two compact MLLMs show task performance gains and complementary benefits from IEC and CEC, with matched visual interventions indicating increased selective sensitivity to answer-relevant regions.
\end{itemize}

\section{Related Work}



\subsection{Visual Evidence and Language Priors}

Prior work examines how MLLMs use visual evidence and how language priors affect their responses.
Diagnostic studies identify failures despite recognizing relevant content \cite{liu2025unveiling}, limitations in fine-grained visual grounding \cite{li2026groundingme}, and prompt-induced hallucinations under conflicting textual and visual information \cite{rudman2026mechanisms}.
Related analyses show that extended reasoning can weaken visual grounding \cite{xu2026more}, while reinforcement post-training can improve reasoning performance even when essential input information is corrupted \cite{zhang2026understanding}.
To mitigate these issues, decoding methods contrast predictions under original and distorted images \cite{leng2024mitigating} or strengthen image--text dependency through mutual-information-based calibration \cite{fang2026grounding}.
Other inference-time approaches intervene in attention heads or internal representations to reduce hallucinations \cite{ji2026causallens,liu2026vision}.
Training-based approaches include visual and textual grounding in PostAlign \cite{wu2026postalign}, modality-aware invariance and sensitivity constraints in MoD-DPO \cite{chaubey2026mod}.

\subsection{Test-Time Scaling and Adaptation}

Test-time computation can improve predictions through frozen-model inference or adaptation using inference-time signals.
Test-time scaling explores sampled responses through self-consistency \cite{wang2023selfconsistency}, structured reasoning \cite{xu2025llava}, and reward-guided decoding \cite{manas2025controlling}.
Multimodal approaches further extend this paradigm through iterative perception \cite{yan2026videochat}, multi-round reasoning and refinement \cite{chen2026unit}, and self-verification in diffusion-based multimodal models \cite{xin2026dmllm}.
For compact VLMs, TTAug aggregates token-level predictions across augmented inputs without parameter updates, whereas TTAdapt uses the resulting consensus-based pseudo-labels for parameter adaptation \cite{kaya2026efficient}.
Adaptation methods for contrastive VLMs additionally explore statistical anchoring \cite{zanella2025realistic}, Bayesian adaptation \cite{zhou2025bayesian}, retrieval \cite{fan2025test}, and statistics caching \cite{guan2026statistics}.
Evaluations under realistic and unified protocols highlight sensitivity to test-distribution assumptions and trade-offs between accuracy and reliability \cite{zanella2025realistic,sheng2026illusion}.
For generative language models, QueST performs query-conditioned self-training by fitting generated auxiliary problem--solution pairs with a cross-entropy objective \cite{song2026query}.

\section{Proposed Method}
\label{sec:method}

\subsection{Method Overview}
\label{sec:method_overview}

Given a test instance $x=(I,q)$, our goal is to answer query $q$ using the visual content of image $I$.
VEC-TTA addresses this through three sequential stages.
Specifically, QEE constructs query-conditioned pseudo-supervision, IEC jointly optimizes pseudo-target fitting and prediction consistency across content-preserving visual views, and CEC further calibrates relative answer support by comparing the support for the same answer under each image and its all-black counterpart.
Throughout adaptation, the base parameters $\theta$ remain frozen and only the LoRA parameters $\phi$ are updated.
For each instance, $\phi$ starts from $\phi_0$ and is reset after the final prediction, making VEC-TTA episodic.

\subsection{Query-Conditioned Evidence Elicitation}
\label{sec:qee}
QEE uses the current MLLM to construct an instance-specific set $\mathcal{D}_x$ from $(I,q)$, providing query-conditioned pseudo-supervision shared by the subsequent IEC and CEC updates.

\noindent\textbf{Semantic QA Construction.} 
A single question provides limited supervision about the visual evidence required by the current instance.
QEE therefore augments the original question with supporting and equivalent questions sampled from the current MLLM conditioned on $(I, q)$.
The supporting question $q^{\mathrm{s}}$ asks for a simpler, directly observable fact that can inform the original answer.
The equivalent question $q^{\mathrm{e}}$ varies the wording while retaining the required visual evidence and answer type.
For each question $q_k\in\{q,q^{\mathrm{s}},q^{\mathrm{e}}\}$, the corresponding answer is generated independently as
\begin{equation}
\small
\begin{aligned}
y_k = \operatorname{Decode}
      \left(
      p_{\theta}
      \left(
      \,\cdot\mid I,q_k
      \right)
      \right),
\end{aligned}
\label{eq:qee_answers}
\end{equation}
where $p_{\theta}$ indicates the frozen base model and $\operatorname{Decode}$ indicates decoding operation.
This produces the original, supporting, and equivalent triples $(I,q,y)$, $(I,q^{\mathrm{s}},y^{\mathrm{s}})$, and $(I,q^{\mathrm{e}},y^{\mathrm{e}})$.


\noindent\textbf{Visual QA Construction.} 
QEE further augments the $\mathcal{D}_x$ with two visual views of the original image.
The weak view provides semantics-preserving augmentation, while the black-image view provides a reference with the visual content removed.
A weak transformation applies random photometric perturbations, such as brightness and contrast changes, while preserving task-relevant content, producing a base weak image $I^{\mathrm{w}}$.
Then QEE reuses $y$ to form $(I^{\mathrm{w}},q,y)$.
For the black-image view, QEE replaces the original image with a black image $I^{\mathrm{n}}$ and decodes
\begin{equation}
\small
\begin{aligned}
\hat{y}^{\mathrm{n}}
    = \operatorname{Decode}
      \left( p_{\theta} \left( \,\cdot\mid I^{\mathrm{n}},q \right) \right).
\end{aligned}
\label{eq:null_visual_probe}
\end{equation}
We use $\hat{y}^{\mathrm{n}}$ to construct a prior-aware version $q^{\mathrm{p}}$ of the original question.
QEE then restores the original image and reuses $y$ to form $(I,q^{\mathrm{p}},y)$.
Thus, the answer generated from the black image is used only for question construction and never as a pseudo-target.
\begin{equation}
\small
\begin{aligned}
\mathcal{D}_x
    = \left\{
      (J_k,q_k,y_k)
      \right\}_{k=1}^{N},
\end{aligned}
\label{eq:qee_bank}
\end{equation}
where $J_k$ denotes the visual input associated with each entry.
The same dataset $\mathcal{D}_x$ is shared by IEC and CEC without regenerating its questions or targets.

\subsection{Invariant Evidence Consolidation}
\label{sec:iec}
Given $\mathcal{D}_x$, 
IEC supplements pseudo-target fitting with an explicit cross-view consistency constraint, jointly optimizing answer likelihood and prediction agreement across paired visual inputs.

\noindent\textbf{Online Weak Pairing.}
The weak image constructed by QEE is a fixed entry in $\mathcal{D}_x$, whereas IEC additionally samples new weak views for each entry in $\mathcal{D}_x$ during adaptation.
At each IEC update $s$, we sample a new weak perturbation $\epsilon_k^{(s)}$ for every $(J_k,q_k,y_k)\in\mathcal{D}_x$ and construct
\begin{equation}
\small
\begin{aligned}
\widetilde{J}_k^{(s)}
    = \mathcal{T}_{\mathrm{w}}
       \left(
       J_k;\epsilon_k^{(s)}
       \right), \
\widetilde{\mathcal{D}}_x^{(s)}
    = \left\{
       (\widetilde{J}_k^{(s)},q_k,y_k)
       \right\}_{k=1}^{N}.
\end{aligned}
\label{eq:iec_online_weak}
\end{equation}
These online views are resampled at every update and are used only during IEC.
Since $\mathcal{T}_{\mathrm{w}}$ preserves task-relevant visual content, each pair shares the same query and pseudo-target.

\noindent\textbf{Invariant Evidence Fitting.}
Given the paired views $(J_k,\widetilde{J}_k^{(s)})$, IEC fits the same pseudo-target under both views, which are assumed to preserve the task-relevant content.
For a visual input $J$ and a query--answer pair $(q_k,y_k)$, the answer-only teacher-forced cross-entropy is
\begin{equation}
\small
\begin{aligned}
\mathcal{L}_{\mathrm{CE}}(J,q_k,y_k)
    = -\frac{1}{|y_k|}
      \sum_{t=1}^{|y_k|}
      \log p_{\theta,\phi}
      \left(
      y_{k,t}\mid J,q_k,y_{k,<t}
      \right).
\end{aligned}
\label{eq:token_ce}
\end{equation}
Prompt and padding positions are masked so that supervision is applied only to the pseudo-target answer tokens. 
IEC applies this objective to both the bank entries and their online weak views:
\begin{equation}
\small
\begin{aligned}
\mathcal{R}_{\mathrm{pos}}
    = \frac{1}{N}
       \sum_{k=1}^{N}
       \mathcal{L}_{\mathrm{CE}}(J_k,q_k,y_k), \
\mathcal{R}_{\mathrm{w}}^{(s)}
    = \frac{1}{N}
       \sum_{k=1}^{N}
       \mathcal{L}_{\mathrm{CE}}
       (\widetilde{J}_k^{(s)},q_k,y_k).
\end{aligned}
\label{eq:iec_fitting_risks}
\end{equation}
Beyond fitting the same answer, IEC encourages the two views to produce consistent next-token distributions.
For the same query $q_k$ and teacher-forced prefix $y_{k,<t}$, we denote the full-vocabulary next-token distributions under $J_k$ and $\widetilde{J}_k^{(s)}$ by $p_{k,t}$ and $\widetilde{p}_{k,t}^{(s)}$, respectively.
We align them using stop-gradient symmetric KL divergence:
\begin{equation}
\small
\begin{aligned}
D_{\mathrm{SKL}}^{(s)}= \frac{1}{2N} \sum_{k=1}^{N} \frac{1}{|y_k|} \sum_{t=1}^{|y_k|}
       \Big[ D_{\mathrm{KL}} \left(  \operatorname{sg}[p_{k,t}]  \,\|\,\widetilde{p}_{k,t}^{(s)}    \right) +
       D_{\mathrm{KL}} \left(  \operatorname{sg}[\widetilde{p}_{k,t}^{(s)}]  \,\|\,p_{k,t} \right)
       \Big].
\end{aligned}
\label{eq:iec_consistency}
\end{equation}

Here, $\operatorname{sg}$ stops gradients through the reference distribution in each direction.
With $\theta$ frozen, IEC updates the LoRA parameters from $\phi_0$ to $\phi{\mathrm{IEC}}$ with the following objective:
\begin{equation}
\small
\begin{aligned}
\mathcal{L}_{\mathrm{IEC}}^{(s)}
    = \mathcal{R}_{\mathrm{pos}}
      + \lambda_{\mathrm{w}}\mathcal{R}_{\mathrm{w}}^{(s)}
      + \lambda_{\mathrm{KL}}D_{\mathrm{SKL}}^{(s)}.
\end{aligned}
\label{eq:iec_objective}
\end{equation}

\subsection{Counterfactual Evidence Calibration}
\label{sec:cec}
Given $\mathcal{D}_x$, CEC calibrates relative answer support by comparing the support for each pseudo-target under its associated image and an all-black counterpart.

\noindent\textbf{Visual Evidence Approximation.} 
To constrain answer support in the absence of visual evidence, CEC replaces each associated image with an all-black counterpart.
This provides an annotation-free reference for comparing support for the same pseudo-target with and without visual input content.
For each $(J_k,q_k,y_k)\in\mathcal{D}_x$, CEC constructs $J_k^{\mathrm{n}} = \mathcal{T}_{\mathrm{n}}(J_k)$, where $\mathcal{T}_{\mathrm{n}}$ replaces $J_k$ with an all-black image of the same size.
The two conditions keep $q_k$ and $y_k$ fixed and differ only in the visual input.
Thus, $J_k^{\mathrm{n}}$ serves as an annotation-free approximation.

\noindent\textbf{Evidence-margin Ranking.} CEC keeps $q_k$ and $y_k$ fixed and defines the evidence margin through their length-normalized cross-entropy:
\begin{equation}
\small
\begin{aligned}
\Delta_k = \mathcal{L}_{\mathrm{CE}}(J_k^{\mathrm{n}},q_k,y_k)-
       \mathcal{L}_{\mathrm{CE}}(J_k,q_k,y_k), \
\mathcal{L}_{\mathrm{CEC}} = \frac{1}{N}\sum_{k=1}^{N}\operatorname{softplus}(-\Delta_k).
\end{aligned}
\label{eq:cec_objective}
\end{equation}
Minimizing $\mathcal{L}_{\mathrm{CEC}}$ favors $\Delta_k>0$, giving the same pseudo-target lower loss under $J_k$ than under $J_k^{\mathrm{n}}$.
The black-image condition introduces no additional target and is used only to compare the support for the same pseudo-target.
Starting from $\phi^{\mathrm{IEC}}$, CEC minimizes $\mathcal{L}_{\mathrm{CEC}}$ to obtain $\phi^{\mathrm{CEC}}$.
The resulting adapter is used for the final prediction and reset before processing the next instance.

\section{Experiments}

\subsection{Experimental Setups}

\noindent\textbf{Evaluation Setup.}
We evaluate VEC-TTA on two MLLMs, SmolVLM2-2.2B-Instruct \cite{marafioti2025smolvlm} and Qwen3-VL-2B-Instruct \cite{yang2025qwen3}, which we refer to as SmolVLM-2B and Qwen-2B, respectively. 
We conduct experiments on five benchmarks, including COCO \cite{chen2015microsoft}, AMBER \cite{wang2023amber}, GQA \cite{hudson2019gqa}, VizWiz \cite{gurari2018vizwiz}, and HalluBench \cite{guan2024hallusionbench}. 
We report ROUGE-L on COCO and accuracy on the remaining four benchmarks. 
We compare VEC-TTA with representative test-time computation methods from two categories:
(1) test-time scaling methods that keep model parameters frozen, including Self-Consistency \cite{wang2023selfconsistency}, which aggregates multiple predictions through majority voting, and SCI \cite{Tang2026ScalingTR};
(2) test-time adaptation methods that update model parameters, including TTAdapt \cite{kaya2026efficient} and QueST \cite{song2026query}.
Vanilla denotes direct inference without additional test-time computation.

\begin{table*}[htb!]
\centering
\caption{Comparison with representative test-time computation methods on two compact MLLMs.}
\vspace{-2mm}
\label{tab:main_results}
\small
\setlength{\tabcolsep}{5pt}
\begin{tabular}{llcccccc}
\toprule
\multirow{2}{*}{\textbf{Backbone}}
& \multirow{2}{*}{\textbf{Method}}
& \multicolumn{5}{c}{\textbf{Benchmark}}
& \multirow{2}{*}{\textbf{Avg.}} \\
\cmidrule(lr){3-7}
& & \textbf{COCO}
& \textbf{AMBER}
& \textbf{GQA}
& \textbf{VizWiz}
& \textbf{HalluBench}
& \\

\midrule
\multirow{6}{*}{SmolVLM-2B}
& Vanilla          & 8.8 & 63.9  & 55.7 & 8.9 & 57.0 & 38.9 \\
& Self-Consistency & 8.1 & 68.9  & 54.9 & 11.7 & 58.5 & 40.4 \\
& SCI              & 9.3 & 74.6  & 52.5 & 19.9 & 53.2 & 41.9 \\
& TTAdapt            & 15.9 & 75.4  & 53.9 & 10.2 & 59.4 & 43.0 \\
& Quest            & 11.5 & 75.2  & 53.9 & 26.8 & 59.9 & 45.5 \\
\cmidrule(lr){2-8}
& \textbf{VEC-TTA} & \textbf{45.3} & \textbf{75.7} & \textbf{57.7} & \textbf{33.0} & \textbf{62.4} & \textbf{54.9}  \\

\midrule
\multirow{6}{*}{Qwen-2B}
& Vanilla          & 15.8 & 62.9  & 58.9 & 25.0 & 64.1 & 45.3 \\
& Self-Consistency & 15.3 & 65.6  & 58.2 & 25.9 & 64.4 & 45.9 \\
& SCI              & 16.7 & 70.3  & \textbf{59.5} & 25.5 & 62.7 & 46.9 \\
& TTAdapt            & 15.9 & 61.6  & 59.1 & 24.5 & 64.5 & 45.1 \\
& Quest            & 24.1 & 76.7  & 58.5 & \textbf{26.2} & 61.4 & 49.38 \\
\cmidrule(lr){2-8}
& \textbf{VEC-TTA} & \textbf{30.8} & \textbf{77.4} & \textbf{59.5} & \textbf{26.2} & \textbf{66.5} & \textbf{52.1}\\

\bottomrule
\end{tabular}
\vspace{-4mm}
\end{table*}

\noindent\textbf{Implementation Details.}
We use LoRA with rank $r=4$ and scaling factor $\alpha=8$ for test-time adaptation.
For each test instance, we perform 5 update steps in each of IEC and CEC, using AdamW with a learning rate of $1\times10^{-4}$.
For IEC, we set $\lambda_{\mathrm{w}}=0.5$ and $\lambda_{\mathrm{KL}}=0.1$.
All experiments are conducted on 8 NVIDIA A6000 GPUs.

\subsection{Overall Comparisons}

\noindent\textbf{Main Results.}
Table~\ref{tab:main_results} summarizes the overall performance of VEC-TTA.
The gains are particularly pronounced on SmolVLM-2B, where VEC-TTA reaches 45.3 \% ROUGE-L on COCO, outperforming the strongest methods by 29.4 \%.
VEC-TTA also achieves strong performance on Qwen-2B, showing consistent improvements across the evaluated benchmarks.
Overall, these results demonstrate that VEC-TTA generalizes across different compact MLLM backbones and image-conditioned tasks, supporting the effectiveness of the proposed test-time adaptation framework.

\subsection{Further Analysis}

\noindent\textbf{Ablation Study.}
Table~\ref{tab:component_ablation} examines the contributions of IEC and CEC.
We keep QEE fixed because it provides the pseudo-supervision shared by both stages, and removing it would change their common supervision source rather than isolate either optimization component.
(1) Comparing Experiments 0 and 1 shows that IEC improves performance across all five benchmarks, supporting the effectiveness of combining pseudo-target fitting with cross-view consistency.
(2) Comparing Experiments 0 and 2 shows that CEC also improves performance without the IEC stage, supporting the utility of relative answer-support calibration between associated images and all-black counterparts.
(2) Experiment 3 improves upon the IEC-only setting in Experiment 1.
IEC fits pseudo-targets under semantics-preserving visual variations, while CEC further enlarges their support margin against the all-black counterpart, making them complementary.

\begin{figure}[!htb]
    \centering
    \begin{minipage}[t]{0.33\linewidth}
        \centering
        \includegraphics[width=\linewidth]{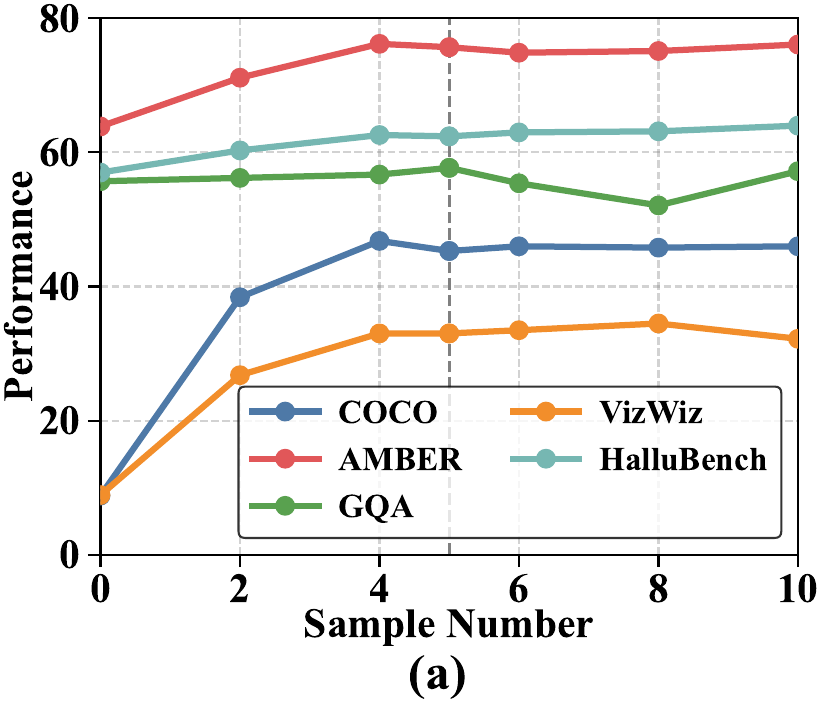}
    \end{minipage}
    \begin{minipage}[t]{0.32\linewidth}
        \centering
        \includegraphics[width=\linewidth]{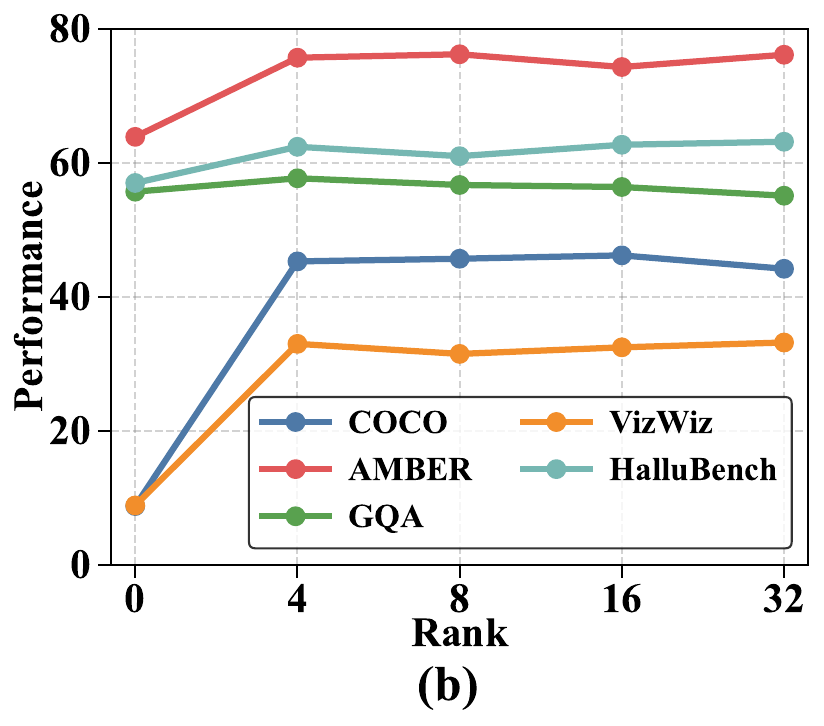}
    \end{minipage}
    \begin{minipage}[t]{0.32\linewidth}
        \centering
        \includegraphics[width=\linewidth]{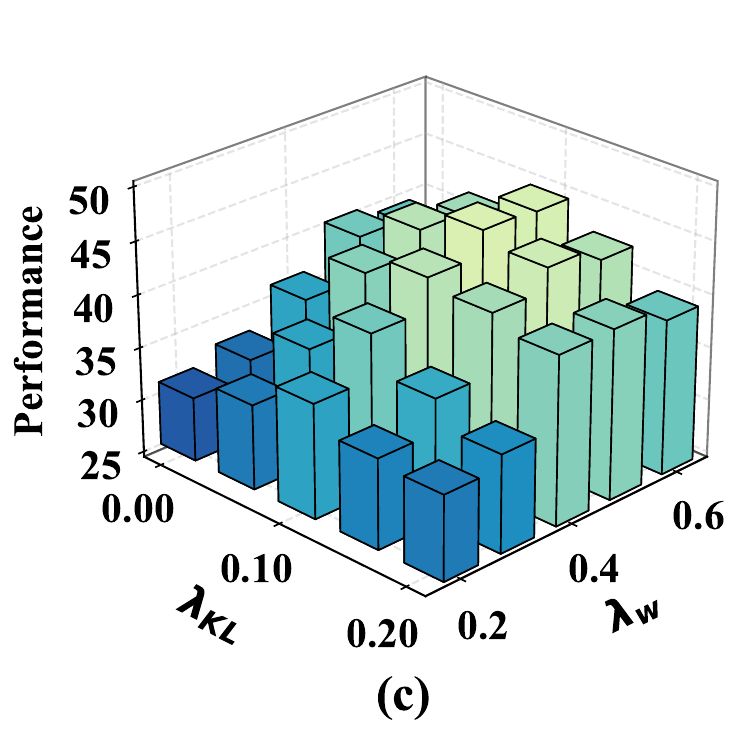}
    \end{minipage}
    \vspace{-2mm}
    \caption{
    Hyperparameter analysis of (a) the number of pseudo-supervision samples, (b) LoRA rank, and (c) IEC loss weights.
    }
    \label{fig:hyper}
    \vspace{-2mm}
\end{figure}

\noindent\textbf{Hyperparameter Analysis.}
Figure~\ref{fig:hyper} examines 3 aspects of the adaptation configuration.
(a) Increasing the pseudo-supervision budget improves performance across five benchmarks, with limited gains beyond four to five entries.
Our default $N=5$ covers all five QEE entry types, while expanding to ten entries yields diminishing returns.
(b) With $\alpha/r=2$, performance varies across nonzero LoRA ranks, and larger ranks do not consistently improve results.
This suggests that the adaptation benefits do not require a large low-rank update capacity.
(c) The two IEC loss weights affect performance: increasing $\lambda_{\mathrm{w}}$ from the lower end of the tested range improves scores, while increasing $\lambda_{\mathrm{KL}}$ produces a non-monotonic response.
The stronger results at intermediate KL weights suggest that cross-view consistency benefits from a balance with pseudo-target fitting.

\begin{figure}[!htb]
    \centering
    \begin{minipage}[t]{0.48\linewidth}
        \centering
        \includegraphics[width=\linewidth]{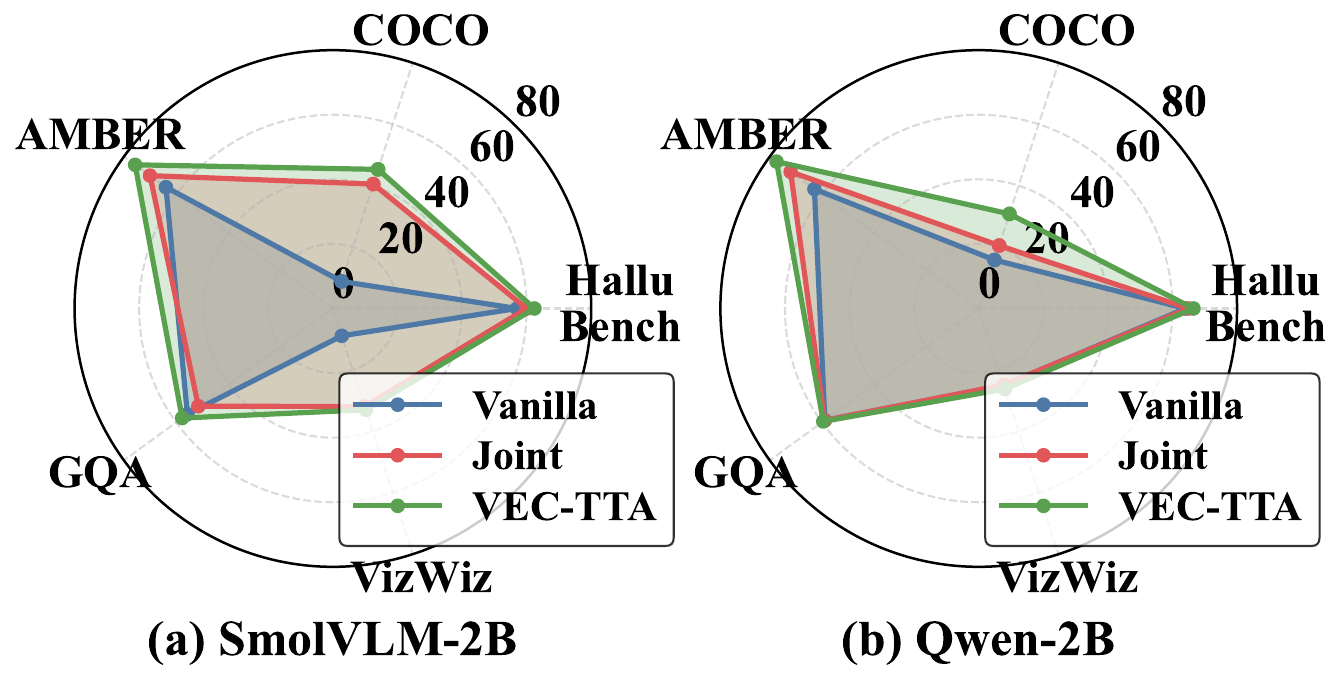}
        \vspace{-2mm}
        \caption{
        Performance comparison between sequential and joint optimization on (a) SmolVLM-2B and (b) Qwen-2B.
        }
        \label{fig:lora-performance}
    \end{minipage}
    \hfill
    \begin{minipage}[t]{0.51\linewidth}
        \centering
        \includegraphics[width=\linewidth]{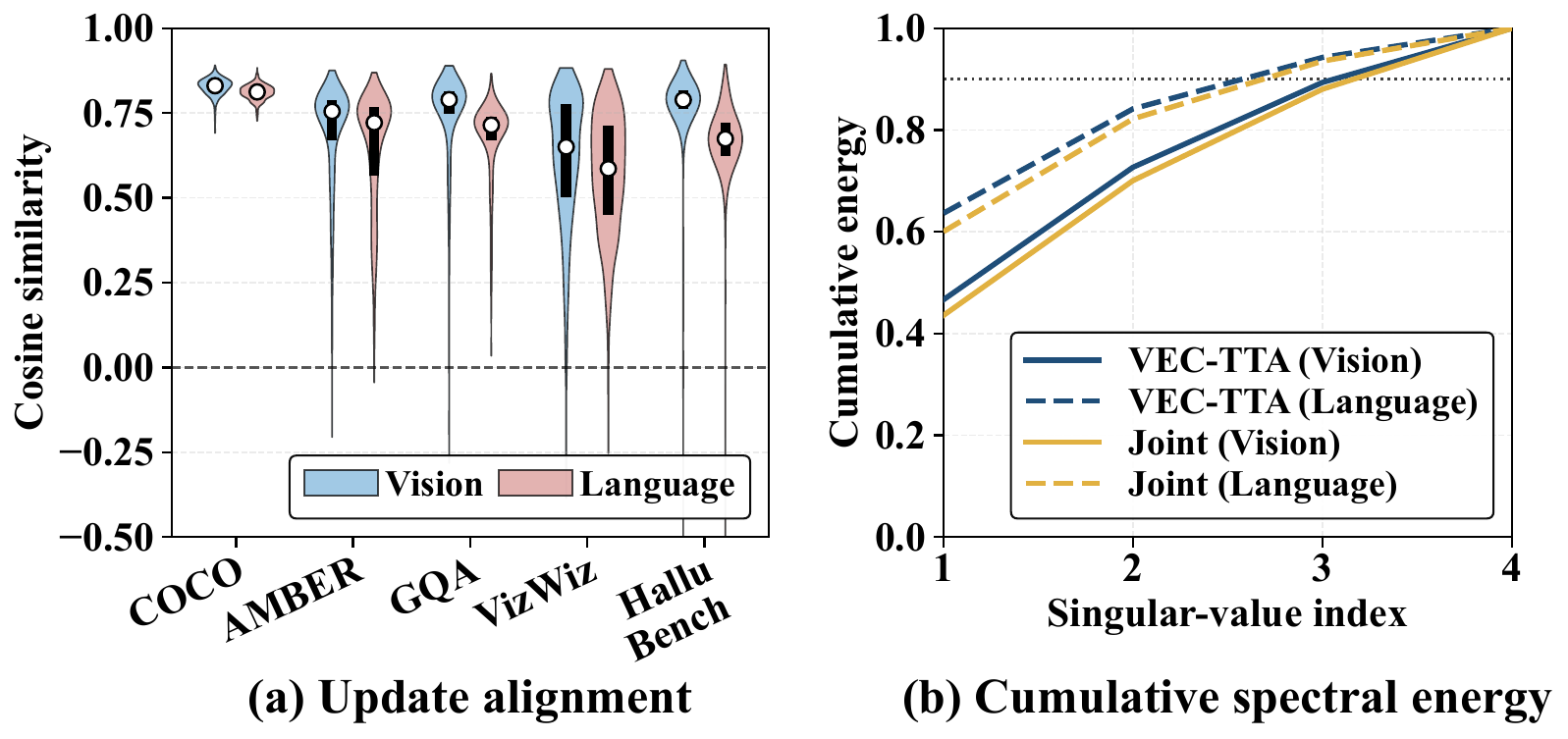}
        \vspace{-2mm}
        \caption{
        LoRA updates produced by sequential and joint optimization:
        (a) update-direction cosine similarity and
        (b) cumulative spectral-energy.
        }
        \label{fig:lora-geo}
    \end{minipage}
    \vspace{-4mm}
\end{figure}

\noindent\textbf{Sequential vs. Joint Optimization.}
In this section, we aim to answer a natural question: \textit{Why does VEC-TTA adopt sequential IEC--CEC optimization instead of jointly optimizing the two objectives from initialization?}
We therefore compare the sequential IEC--CEC schedule with Joint, which optimizes both objectives simultaneously.
As shown in Figure~\ref{fig:lora-performance}, sequential optimization achieves better overall performance on both evaluated backbones.
This result suggests that first fitting the pseudo-supervision under weak-view consistency and then calibrating its relative answer support is more effective than imposing both objectives from the beginning.

\noindent\textbf{Sequential vs. Joint LoRA Updates.}
To further characterize the difference between the two optimization schedules, Figure~\ref{fig:lora-geo} compares their final effective LoRA updates on SmolVLM-2B.
Figure~\ref{fig:lora-geo}(a) shows that the Sequential and Joint updates remain positively aligned overall, but exhibit noticeable directional differences across instances and benchmarks.
In contrast, Figure~\ref{fig:lora-geo}(b) shows closely matched cumulative spectral-energy profiles in both visual and language modules.
Together with the performance results above, these observations suggest that the advantage of sequential optimization is associated with a distinct update direction rather than a substantially different spectral concentration.
This further supports fitting the pseudo-supervision before applying relative visual-support calibration, rather than optimizing both objectives jointly from initialization.

\begin{table}[htb!]
\centering
\caption{Ablation study of our VEC-TTA on SmolVLM-2B.}
\vspace{-2mm}
\label{tab:component_ablation}
\small
\setlength{\tabcolsep}{6pt}
\begin{tabular}{c cc ccccc}
\toprule
\textbf{No.}
& \multicolumn{2}{c}{\textbf{Components}}
& \multicolumn{5}{c}{\textbf{Benchmarks}} \\
\cmidrule(lr){2-3}
\cmidrule(lr){4-8}
& \textbf{IEC}
& \textbf{CEC}
& \textbf{COCO}
& \textbf{AMBER}
& \textbf{GQA}
& \textbf{VizWiz}
& \textbf{HalluBench} \\

\midrule
0 & --           & --           & 8.8  & 63.9  & 55.7 & 8.9 & 57.0 \\

\midrule
1 & $\checkmark$ & --           & 44.2 & 73.2 & 56.6 & 32.8 & 61.3 \\
2 & --           & $\checkmark$ & 26.1 & 72.9 & 55.8 & 26.3 & 60.6 \\

\midrule
3 & $\checkmark$ & $\checkmark$ & \textbf{45.3} & \textbf{75.7} & \textbf{57.7} & \textbf{33.0} & \textbf{62.4} \\

\bottomrule
\end{tabular}
\vspace{-4mm}
\end{table}

\begin{figure}[htb!]
    \centering

    \begin{minipage}[t]{0.3\linewidth}
        \centering
        \includegraphics[width=\linewidth]{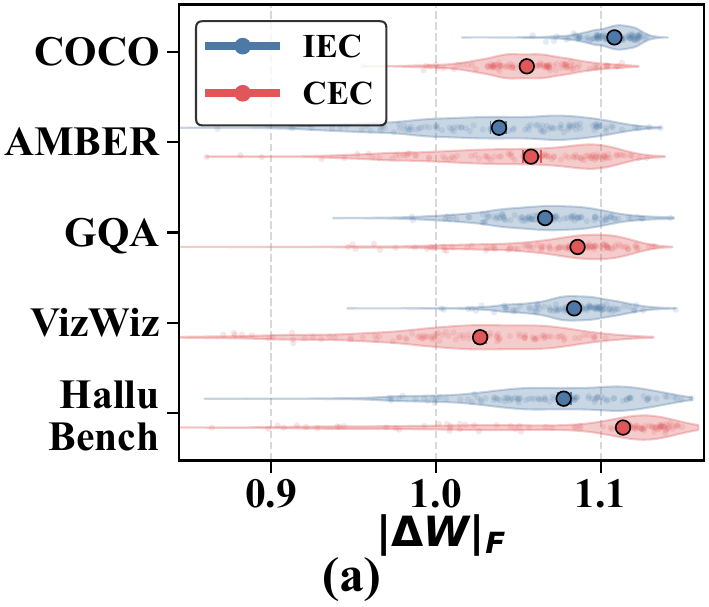}
    \end{minipage}
    \hfill
    \begin{minipage}[t]{0.37\linewidth}
        \centering
        \includegraphics[width=\linewidth]{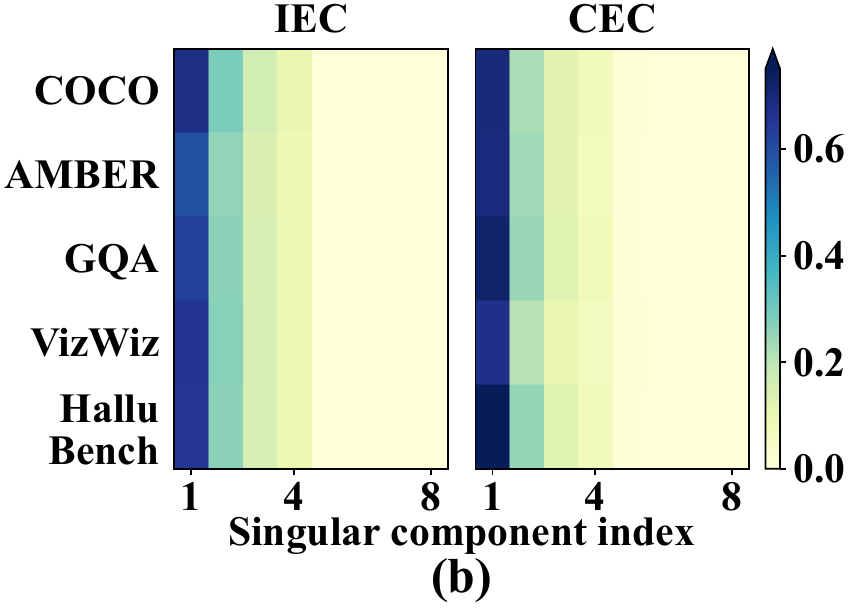}
    \end{minipage}
    \hfill
    \begin{minipage}[t]{0.3\linewidth}
        \centering
        \includegraphics[width=\linewidth]{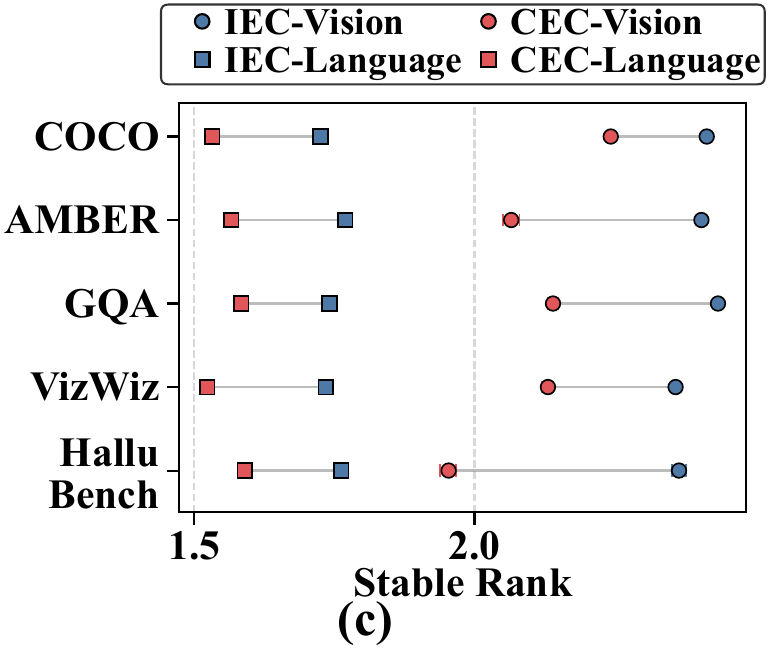}
    \end{minipage}
\vspace{-2mm}
    \caption{
    Stage-wise LoRA update geometry of IEC and CEC:
    (a) Frobenius-norm magnitude,
    (b) singular-value energy distribution, and
    (c) stable rank of visual and language modules.
    }
    \label{fig:stage_comparison}
    \vspace{-2mm}
\end{figure}

\noindent\textbf{Analysis of Stage-wise LoRA Updates.}
We analyze the stage-specific LoRA updates of IEC and CEC to characterize how the two stages modify the adapter.
We compare their update magnitude, spectral-energy distribution, and stable rank \cite{ipsen2025stable}.
Figure~\ref{fig:stage_comparison}(a) shows that IEC and CEC produce updates of comparable magnitude across datasets, indicating that CEC introduces a non-negligible correction after IEC.
Despite their similar scale, the two stages exhibit distinct spectral structures.
As shown in Figure~\ref{fig:stage_comparison}(b), IEC distributes more update energy across the spectrum, whereas CEC concentrates more energy in the leading singular components.
Consistently, Figure~\ref{fig:stage_comparison}(c) shows that CEC exhibits lower stable rank \cite{ipsen2025stable} across both visual and language modules.
These results show that IEC and CEC introduce comparable but structurally distinct  updates, supporting their complementary roles in the two-stage adaptation process.

\noindent\textbf{Analysis of Visual Evidence.}
We evaluate on the region-annotated training split of the Vision-OPD-6K \cite{yuan2026vision}, using reference answers only for scoring.
To assess selective sensitivity to answer-relevant visual content, we compare the original image with matched masking of either the annotated evidence region or a same-sized, non-overlapping control region.
As shown in Table~\ref{tab:vision_opd}, IEC-only improves original-image accuracy over Vanilla on both backbones and increases the evidence--control NLL gap (ES).
These results suggest that pseudo-target fitting with weak-view consistency already contributes to predictions that are more selectively sensitive to answer-relevant visual content.
Building on IEC, CEC improves original-image accuracy and increases ES, while accuracy under control masking remains close to that on the original images.
Together, these comparisons support the complementary contributions of evidence consolidation and relative-support calibration to improving predictions and their selective sensitivity to visual evidence.
We further examine the proxy gap (PG) to assess the discrepancy between black-image replacement and local evidence masking.
Although IEC-only improves accuracy and ES, it does not consistently reduce PG relative to Vanilla.
Adding CEC reduces PG on both backbones, tightening the theoretical bound on the  calibration-objective discrepancy.

\begin{table}[htb!]
\centering
\caption{Visual intervention results on Vision-OPD-6K. ES denotes the evidence--control NLL gap, and PG denotes the black-image--evidence-masking NLL gap.}
\vspace{-2mm}
\label{tab:vision_opd}
\small
\setlength{\tabcolsep}{5pt}
\begin{tabular}{llccccc}
\toprule
\multirow{2}{*}{\textbf{Backbone}} & \multirow{2}{*}{\textbf{Method}} & \multicolumn{3}{c}{\textbf{Accuracy (\%)}} & \multicolumn{2}{c}{\textbf{NLL Diagnostics}} \\
\cmidrule(lr){3-5}
\cmidrule(lr){6-7}
& & \textbf{Original} & \textbf{Evidence} & \textbf{Control} & \textbf{ES} & \textbf{PG} \\
\midrule
\multirow{4}{*}{SmolVLM-2B}
& Vanilla & 36.6 & 29.8 & 34.1 & 0.18 & 0.61 \\
& TTAdapt & 36.3 & 29.8 & 34.1 & 0.19 & 0.61 \\
& IEC-only & 37.6 & 27.1 & 36.5 & 0.25 & 0.80 \\
& \textbf{VEC-TTA} & 39.3 & 23.2 & 38.6 & 0.65 & 0.32 \\
\midrule
\multirow{4}{*}{Qwen-2B}
& Vanilla & 45.2 & 27.3 & 43.6 & 0.71 & 1.71 \\
& TTAdapt & 45.0 & 27.5 & 44.4 & 0.71 & 1.70 \\
& IEC-only & 45.4 & 27.9 & 44.8 & 0.87 & 1.46 \\
& \textbf{VEC-TTA} & 46.7 & 25.9 & 45.6 & 1.93 & 0.90 \\
\bottomrule
\end{tabular}
\vspace{-2mm}
\end{table}

\begin{table}[htb!]
\centering
\caption{Prediction transitions on SmolVLM-2B relative to the vanilla model and TTAdapt. ``T'' and ``F'' denote correct and incorrect predictions, respectively.}
\vspace{-2mm}
\label{tab:comparison}
\small
\setlength{\tabcolsep}{7pt}

\begin{tabular}{c ccc ccc}
\toprule
\multirow{2}{*}{\textbf{Dataset}} & \multicolumn{3}{c}{\textbf{Vanilla vs. VEC-TTA}} & \multicolumn{3}{c}{\textbf{TTAdapt vs. VEC-TTA}} \\
\cmidrule(lr){2-4} \cmidrule(lr){5-7}
& \textbf{F$\rightarrow$T} & \textbf{T$\rightarrow$F} & \textbf{T$\rightarrow$T} & \textbf{F$\rightarrow$T} & \textbf{T$\rightarrow$F} & \textbf{T$\rightarrow$T} \\
\midrule
AMBER      & 17.7  & 5.9   & 58.0  & 6.3  & 6.0   & 69.4  \\
GQA        & 6.4   & 4.4   & 51.3  & 5.1   & 1.3  & 52.6  \\
VizWiz     & 25.7  & 1.6   & 7.3   & 22.9  & 0.1   & 10.1  \\
HalluBench & 13.8 & 8.4  & 48.6   & 12.5 & 9.5  & 49.9 \\
\bottomrule
\end{tabular}
\vspace{-2mm}
\end{table}

\noindent\textbf{Analysis on Prediction Transition.}
To better understand how VEC-TTA changes model predictions, we analyze instance-level correctness transitions relative to the vanilla model and TTAdapt.
Table~\ref{tab:comparison} reports results on four accuracy-based benchmarks; COCO is excluded because its primary metric is ROUGE-L.
Across all benchmarks, F$\rightarrow$T transitions consistently exceed T$\rightarrow$F transitions, showing that the performance gains are driven primarily by correcting previous errors.
This pattern is particularly pronounced on VizWiz, where VEC-TTA yields 25.7\% F$\rightarrow$T versus 1.6\% T$\rightarrow$F relative to the vanilla model, and 22.9\% versus 0.1\% relative to TTAdapt.

\begin{figure}[htb!]
    \centering

    \includegraphics[width=0.95\linewidth]{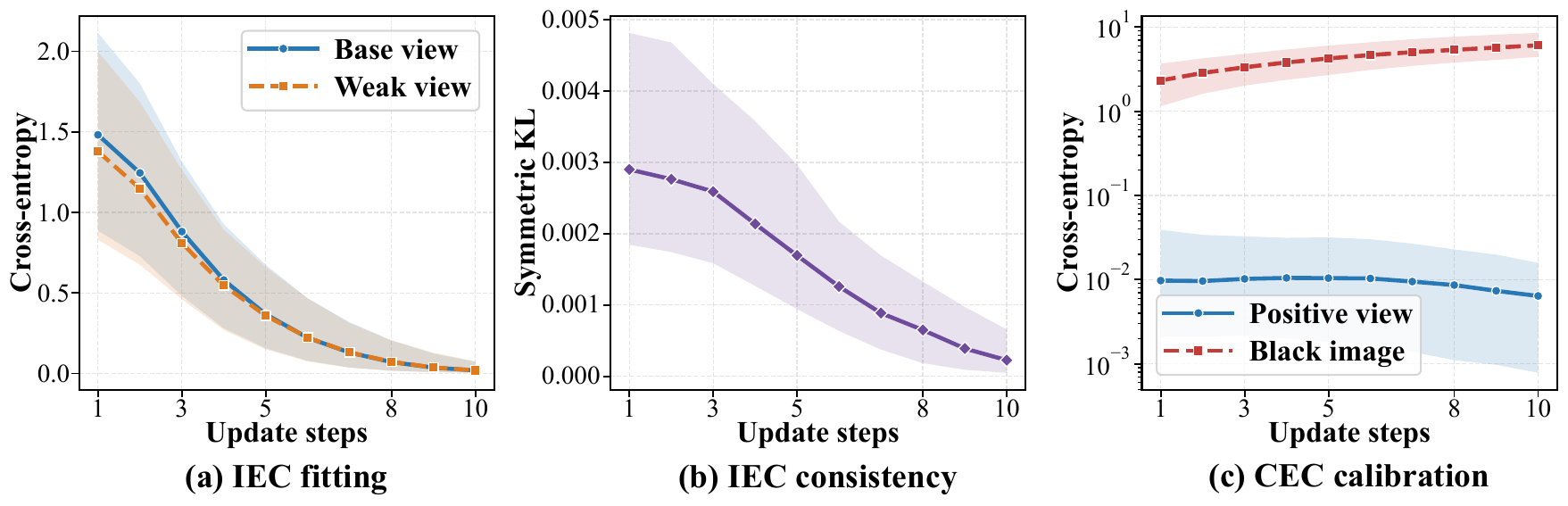}
    \vspace{-2mm}
    \caption{
    Training dynamics on VizWiz:
    (a) pseudo-target fitting,
    (b) weak-view consistency during IEC, and
    (c) relative visual-support calibration during CEC.
    }
    \label{fig:training_dynamics_VizWiz}
    \vspace{-4mm}
\end{figure}

\begin{figure}[!htb]
    \centering
    \begin{minipage}[t]{0.46\linewidth}
        \centering
        \includegraphics[width=\linewidth]{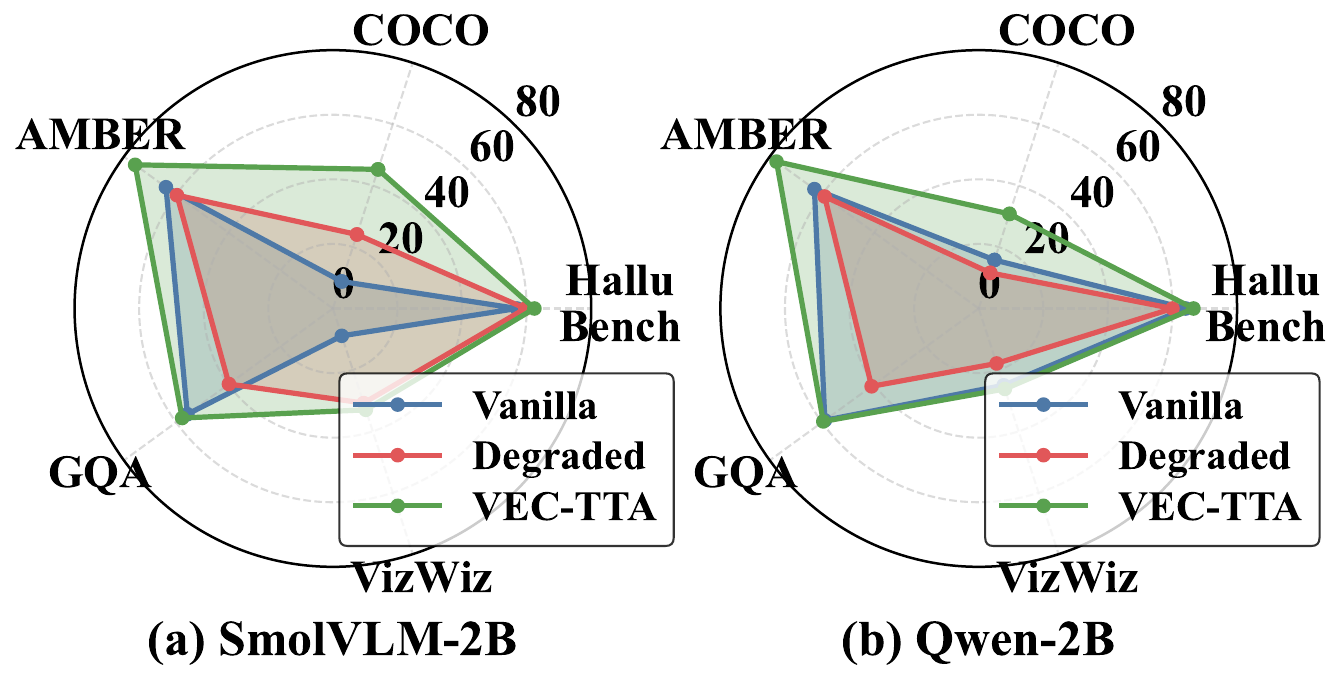}
        \caption{
        Visualization of performance under degraded pseudo-supervision.
        }
        \label{fig:degraded}
    \end{minipage}
    \hfill
    \begin{minipage}[t]{0.52\linewidth}
        \centering
        \includegraphics[width=\linewidth]{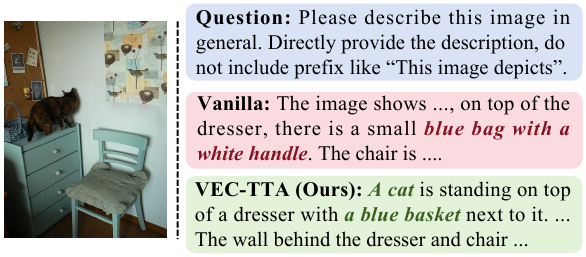}
        \caption{Qualitative comparison on COCO between the vanilla model and VEC-TTA.}
        \label{fig:qualitative}
    \end{minipage}
    \vspace{-6mm}
\end{figure}

\noindent\textbf{Analysis of Training Dynamics.}
Figure~\ref{fig:training_dynamics_VizWiz} examines the two-stage adaptation process on VizWiz.
We extend each stage from the default 5 steps to 10 to track how the optimization metrics evolve over a longer adaptation horizon.
During IEC, the pseudo-target cross-entropy decreases for both the entries in $D_x$ and their online weak views in Figure~\ref{fig:training_dynamics_VizWiz}(a), while the decreasing symmetric KL in Figure~\ref{fig:training_dynamics_VizWiz}(b) indicates increasingly consistent full-vocabulary next-token distributions across paired views.
During CEC, the black-image cross-entropy increases substantially while the cross-entropy under the associated image remains comparatively low.
This widens the support margin primarily by reducing pseudo-target support in the absence of visual content, consistent with CEC's role in constraining persistent answer support under this condition. 

\noindent\textbf{Effect of Pseudo-Supervision Quality.}
To examine the role of pseudo-supervision quality in $D_x$, we construct a degraded variant in which auxiliary questions are generated from the original image, while their answers are generated using an all-black image.
During adaptation, these degraded answers are fitted using the original or weakly augmented images, and CEC continues to compare their support under the original and black-image conditions.
Evaluation is performed on the original benchmark images.
As shown in Figure~\ref{fig:degraded}, this degraded supervision substantially reduces the gains of VEC-TTA across both backbones and most benchmarks.
These results highlight the importance of pseudo-supervision quality for both IEC and CEC.
IEC fits the supplied pseudo-targets while encouraging cross-view consistency, but agreement across views does not by itself ensure that these targets are correct.
CEC subsequently calibrates the relative support for the same targets under the associated and black-image conditions, without directly verifying their correctness.
The performance degradation therefore suggests that evidence consolidation and relative-support calibration cannot fully compensate for degraded pseudo-supervision.

\noindent\textbf{Qualitative Analysis.}
Since most evaluated benchmarks require short direct answers, we use COCO for qualitative visualization, where free-form descriptions provide a clearer view of how visual content is reflected in model outputs.
As shown in Figure~\ref{fig:qualitative}, the vanilla model overlooks the salient cat in the scene and introduces an inaccurate fine-grained attribute by describing the blue handle of the basket as white.
In contrast, VEC-TTA identifies the cat and focuses on other directly observable content, including the blue basket.
This suggests that our proposed method VEC-TTA ties model predictions more closely to key visual evidence.

\section{Conclusion}
We introduced VEC-TTA, a test-time adaptation framework for compact MLLMs motivated by the observation that model predictions can remain insufficiently grounded in query-relevant visual evidence.
Using temporary low-rank updates, VEC-TTA combines query-conditioned pseudo-supervision with pseudo-target fitting and weak-view consistency, followed by relative-support calibration between associated images and their all-black counterparts.
Experiments on two compact MLLMs show improved performance across multiple benchmarks, while ablations support the complementary roles of IEC and CEC.
Matched visual interventions further indicate that the adapted predictions are more selectively sensitive to answer-relevant visual regions.

\bibliography{iclr2027_conference}
\bibliographystyle{iclr2027_conference}

\end{document}

%% file: math_commands.tex
\usepackage{amsmath,amsfonts,bm}

\def\eqref#1{equation~\ref{#1}}

\def\1{\bm{1}}

\DeclareMathAlphabet{\mathsfit}{\encodingdefault}{\sfdefault}{m}{sl}
\SetMathAlphabet{\mathsfit}{bold}{\encodingdefault}{\sfdefault}{bx}{n}

